\documentclass[11pt]{article}

\usepackage[a4paper,margin=2.5cm]{geometry}
\usepackage[T1]{fontenc}
\usepackage{lmodern}
\usepackage{amsmath,amssymb}
\usepackage{graphicx}
\usepackage{booktabs}
\usepackage{float}
\usepackage[font=small,labelfont=bf]{caption}
\usepackage[numbers,square,comma,sort&compress]{natbib}
\usepackage{authblk}
\usepackage{setspace}
\usepackage[hidelinks]{hyperref}

\graphicspath{{figures/}}

\title{Supervised Machine Learning Enables Portable, Reference-Free Imputation of Common Structural Variants}

\author[1,*]{Dat Thanh Nguyen}
\author[1,2]{Alexey A. Shadrin}
\author[1]{Ole A. Andreassen}
\author[1,3,*]{Oleksandr Frei}
\affil[1]{Centre for Precision Psychiatry, Division of Mental Health and Addiction, Institute of Clinical Medicine, University of Oslo, Oslo, Norway}
\affil[2]{KG Jebsen Centre for Neurodevelopmental Disorders, University of Oslo and Oslo University Hospital, Oslo, Norway}
\affil[3]{Department of Pharmacy, Section for Pharmacology and Pharmaceutical Biosciences, University of Oslo, Oslo, Norway}
\affil[*]{Corresponding authors: \href{mailto:dat.nguyen@medisin.uio.no}{dat.nguyen@medisin.uio.no} and \href{mailto:oleksandr.frei@medisin.uio.no}{oleksandr.frei@medisin.uio.no}}
\date{}

\begin{document}

\maketitle

\begin{abstract}
Structural variants (SVs) are biologically important,
yet their imputation from genotyping arrays remains less developed
than that of single-nucleotide polymorphisms. Standard imputation tools
are hidden Markov models that need the individual-level genotypes of the
reference panel at every run. We formulate SV imputation as
supervised learning from the surrounding short variants and implement it
in SNP2SV. We trained one convolutional neural network (CNN) per
chromosome and, as a simpler alternative, one LightGBM model per SV. Once
trained, the models impute a new cohort without access to the reference
panel. We compared both with Beagle 5.4, Minimac4 4.1.6, STICI 1.1 and a best-tag-SNP
baseline by cross-validation on an 888-sample multi-ancestry long-read SV
panel. For common SVs (minor allele frequency of $5\%$ or more), both trained
models were more accurate than Beagle 5.4 and Minimac4 4.1.6. Per-SV LightGBM
with hyperparameter tuning had the highest mean $r^2$ (0.612 and 0.617 on
chromosomes 1 and 2), followed by the CNN (0.600 and 0.603), compared with
0.577 and 0.579 for Beagle 5.4 and 0.537 and 0.539 for Minimac4 4.1.6.
Tuned LightGBM was more accurate than Beagle 5.4 for $82\%$ and $83\%$ of
SVs, and the CNN for $69\%$ and $71\%$. Both models lost no accuracy when the
target samples were phased separately from the training samples, as a new
cohort would be. Beagle 5.4 remained more
accurate for rare and low-frequency SVs. Supervised models trained once on
a reference panel can therefore impute common SVs from array data, either
with one model per SV for the highest accuracy or with one CNN of about
2.9 million parameters per chromosome for the simplest deployment.
\end{abstract}


\section{Introduction}

Over the last decade, population-scale sequencing studies have shown that
structural variants (SVs), including insertions, deletions, inversions,
duplications and other rearrangements of at least 50 base pairs, make up
most of the nucleotides that vary among human
genomes~\citep{sudmant2015sv}. Long-read sequencing of human populations
has captured more than 100,000 SVs in each of several studies, and many of
these SVs are missed by short read sequencing~\citep{ebert2021hgsvc,beyter2021icelanders,schloissnig2025longread}.
Multiple studies have shown that SVs are functionally important. SVs are
enriched at loci identified by genome-wide association studies (GWAS) and
among expression quantitative trait loci (eQTLs)~\citep{sudmant2015sv}.
Statistical fine-mapping estimated that SVs are the causal variants at 3.5
to 6.8\% of eQTLs, with larger effects than single-nucleotide
polymorphisms (SNPs)~\citep{chiang2017svexpression}. SVs also account for
25 to 29\% of the rare protein-truncating events per genome~\citep{collins2020gnomadsv}.
At the trait level, SVs are enriched for the heritability of many complex
traits~\citep{nguyen2026svheritability}, and an analysis of individual-level
UK Biobank genotypes estimated that SVs contribute at least 4.7\% of the
common genetic variation of complex traits~\citep{bai2026imputesv}. Common
SVs deserve particular attention, because GWAS have the most power for
common variants. GWAS of 54,578 imputed SVs with a minor allele frequency
of at least $1\%$ detected more than 17,000 SV-trait associations in the
UK Biobank~\citep{bai2026imputesv}. Individual SVs have also been linked to
diseases and other traits, such as a rare deletion in \emph{PCSK9} that
was associated with lower LDL cholesterol~\citep{beyter2021icelanders}.

Genotype imputation, which predicts genotypes at unassayed variants from
nearby array markers, is the standard way to increase the number of
variants available for association studies. For SNPs, imputation is well
established, and hidden Markov model (HMM) methods such as
Beagle~\citep{browning2007beagle,browning2018beagle5,browning2021beagle5},
Minimac4~\citep{das2016minimac4} and IMPUTE5~\citep{rubinacci2020impute5},
often after phasing with tools such as SHAPEIT5~\citep{hofmeister2023shapeit5},
are widely used together with large
sequenced reference panels, such as those of the Haplotype Reference
Consortium~\citep{hrc2016} and TOPMed~\citep{taliun2021topmed}. These
methods use the reference panel itself as the haplotype model, so they
require both the phased reference panel and the genotype data of the target
cohort to be available within the same computing environment. This
requires either transferring the reference panel to where the target data
are hosted or transferring the target data to where the reference panel
is hosted. While reference panels built from public datasets, such as the
1000 Genomes Project, can be freely distributed, most large reference
panels are subject to data-sharing restrictions that prevent
redistribution of individual-level genetic data. Such panels are therefore
typically made available through imputation
servers~\citep{das2016minimac4,hrc2016,taliun2021topmed}. Other large
cohorts keep individual-level sequence data in controlled analysis
environments, as in the All of Us Research
Program~\citep{allofus2024}. However, this limits their use for imputing
cohorts whose genotype data cannot be transferred to external computing
environments due to legal or data governance restrictions.

SV imputation has followed the same model. Long-read reference panels now
allow SVs to be imputed from SNP data, from about 134,000 SVs imputed into
about 166,000 Icelanders~\citep{beyter2021icelanders} to multi-ancestry panels
offered for download or as a web application~\citep{elife2025svpanel,bai2026imputesv}.
SV imputation has also been developed in other species, for example from
low-coverage sequencing in Atlantic salmon~\citep{gundappa2025svimputation}.
These panels carry the same requirement as SNP panels. For example, the
multi-ancestry long-read panel used in this work~\citep{elife2025svpanel}
is applied with Beagle and therefore must be available at every run. As long-read sequencing extends
to large cohorts~\citep{beyter2021icelanders}, SV panels built
from them are likely to face the same restrictions on redistribution as
SNP panels. An alternative is to call or genotype SVs directly in each new
cohort, either with read-based
callers~\citep{smolka2024sniffles2,chen2016manta,rausch2012delly} or with
pangenome genotypers such as PanGenie~\citep{ebler2022pangenie}, which
genotypes SVs from k-mer evidence against haplotype-resolved assemblies.
However, these approaches require sequencing reads for every sample,
which array-based studies do not have.

Common SVs number in the hundreds of thousands genome-wide, several orders of
magnitude fewer than common SNPs, so learning a supervised model that
predicts these SVs is computationally tractable, whereas the same approach
would be prohibitive at SNP scale. For example, one model per variant is
feasible for the SVs of a chromosome but not for its millions of SNPs.
For the same reason, the size of a trained model grows with the number of
variants it predicts, which for SVs is small enough that one model can
cover all SVs of a chromosome, whereas deep learning SNP imputation methods
such as STICI split each chromosome into chunks~\citep{mowlaei2025stici}. Machine learning has already been applied to
SNP imputation using
autoencoders~\citep{song2022autoencoder,chen2019scda,dias2022refimpute},
recurrent neural
networks~\citep{kojima2020rnnimp,kojima2024twostage,duong2023grud} and
transformers~\citep{mowlaei2025stici} (reviewed
in~\citep{naito2024review}), as well as to HLA
imputation~\citep{naito2021deephla,tanaka2024hlarimnt}. Several of these
methods report that, once trained, the model imputes new samples without
the reference
panel~\citep{dias2022refimpute,duong2023grud,kojima2024twostage,kojima2020rnnimp}.
Random forests have also been used to genotype SVs at a
single locus, the alpha globin region, from short-read
data~\citep{hansen2023rfsvgenotyping}. However, to our knowledge, these trained models have not been used to
impute SVs from array data.

To address this gap, we formulate SV imputation from array data as a
supervised learning task and implement it in the tool SNP2SV. We trained one
convolutional neural network (CNN) per chromosome (SNP2SV-CNN), which predicts every
SV on the chromosome from all of its short variants, and, as a simpler
alternative, one LightGBM~\citep{ke2017lightgbm} model per SV from the
short variants that flank it (SNP2SV-LightGBM). Once trained, the models need only the array genotypes of a
new cohort, which is known as \emph{reference-free
imputation}~\citep{dias2022refimpute,kojima2024twostage}. The models are
therefore portable, in the sense that the reference genotypes and the
genotypes of a new cohort never need to be in the same place, which
data-sharing restrictions can make impossible. The panel used here is public,
so this study evaluates the accuracy of reference-free imputation rather than
its use under data-sharing restrictions. We compared our reference-free imputation models with conventional imputation
using Beagle 5.4, Minimac4 4.1.6 and a best-tag-SNP baseline, and on chromosome 1
with the transformer STICI 1.1, on the same panel, so
that Pearson $r^2$ coefficients between imputed and actual SV unphased
dosage are directly comparable across methods. We
further stratified accuracy by allele frequency, SV type and ancestry, and
report the size and training cost of each model.

\section{Materials and Methods}
\label{sec:methods}

\subsection{Overview of the study}
\label{sec:overview}
\begin{figure}[t]
\centering
\includegraphics[width=\linewidth]{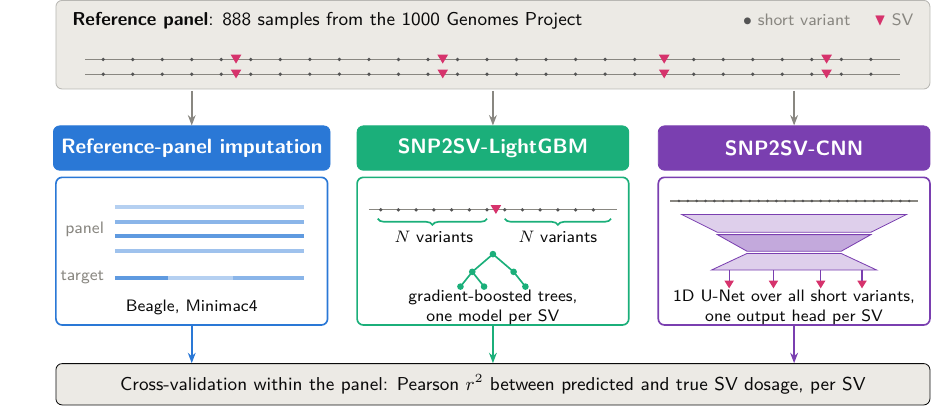}
\caption{Overview of the study design. Reference-panel imputation (Beagle 5.4,
Minimac4 4.1.6) uses the haplotypes of the panel as its model. Per-SV LightGBM
fits one model per SV on the $N$ short variants on each side of the SV
($N=50$ in this study). The whole-chromosome CNN reads all short variants
of a chromosome and predicts every SV through its own output head. All
methods were trained and scored by cross-validation within the panel of
888 samples of the 1000 Genomes Project, on chromosomes 1 and 2; the CNN,
Beagle and Minimac4 also ran on chromosomes 3 to 22. Beagle, Minimac4,
LightGBM and the tag-SNP baseline used 111 folds that each held out eight
samples. The CNN and, on chromosome 1, STICI 1.1 used 10 folds. Accuracy is
the Pearson $r^2$ between the predicted and the true SV dosage, per SV
over all 888 held-out samples.}
\label{fig:schematic}
\end{figure}

An overview of the study is presented in Figure~\ref{fig:schematic}. We
used a long-read SV reference panel of 888 samples from the 1000 Genomes
Project, in which the short variants of each sample are the input and its
SVs are the targets (Section~\ref{sec:panel}). From this panel, SNP2SV
trains two kinds of models. A whole-chromosome CNN reads all short
variants of a phased haplotype and predicts every SV of the chromosome
through its own output head (Section~\ref{sec:cnn}), whereas per-SV
LightGBM fits one model for each SV on the short variants that flank it
(Section~\ref{sec:lightgbm-methods}). Once trained, both models predict
the SVs of a new cohort from its short variants alone. We compared them with reference-panel imputation by Beagle 5.4 and
Minimac4 4.1.6, which use the haplotypes of the panel as their model at every
run, with a model-free tag-SNP baseline (Section~\ref{sec:tagsnp}) and
with the transformer STICI 1.1 (Section~\ref{sec:stici}). All methods were
trained and scored by cross-validation within the panel
(Section~\ref{sec:cv}), and accuracy was the Pearson $r^2$ between the
predicted and the true dosage of each SV over all held-out samples
(Section~\ref{sec:metrics}). Finally, we tested the CNN and LightGBM haplotype
classification on held-out
samples phased separately from the training samples, as a new cohort would be
(Section~\ref{sec:rephase}).

\subsection{SV panel and genotype data}
\label{sec:panel}
We used the multi-ancestry long-read SV reference
panel~\citep{elife2025svpanel}.
The panel comprises 888 samples from the
1000 Genomes Project across five superpopulations, sequenced on the Oxford
Nanopore PromethION P48 (median 15$\times$ coverage) and jointly called
with Sniffles2~\citep{smolka2024sniffles2}, yielding about 107,000 SVs
genome-wide (50\,bp to 30\,Mbp, missingness below $20\%$, PASS filter)
after the original quality control. We used the reduced panel that its
authors built for imputation into the UK Biobank. Its short variants
are the input of every method here (61,977 on chromosome 1 and 62,735 on
chromosome 2), and the SVs are the targets. We analyzed chromosomes 1
(8,232 SVs) and 2 (8,708 SVs). The panel carries the 22 autosomes and no
sex chromosome. We applied no filter on allele frequency or
allele count.
The panel is distributed as phased genotypes, already compatible with
training of the CNN and the LightGBM haplotype strategy. Because all 888
samples were phased together with the SVs, the held-out samples of every
fold carried a phase that a new cohort, phased on its own, does not have;
Section~\ref{sec:rephase} tests the CNN and LightGBM haplotype classification
on held-out samples phased again,
separately from the training samples.

\subsection{Cross-validation design and compute environment}
\label{sec:cv}
\label{sec:compute-env}
For Beagle 5.4, Minimac4 4.1.6, LightGBM and the tag-SNP baseline, we partitioned
the 888 samples into 111 non-overlapping folds of eight samples each, so
that every sample was held out exactly once, and all four used identical
fold assignments. Each CNN reads a whole chromosome, so one fold is one
full training run, and 111 folds would cost 11 times the GPU time of 10.
We therefore used 10 folds for the CNN (88 or 89 held-out samples each),
and the same 10 folds for STICI (Section~\ref{sec:stici}). Each CNN and
each STICI model was trained on 799 or 800 samples, of which STICI kept
16 for validation, whereas each fold of Beagle, Minimac4, LightGBM and the
tag-SNP baseline trained on 880. This difference, if anything, favors
these four methods over the CNN and STICI. For every method, each sample was predicted exactly
once, and per-SV Pearson $r^2$ was computed over the same 888 held-out
predictions. All analyses were run on the Saga HPC cluster (Sigma2/NRIS, Norway) on
Intel Xeon Gold 6130 CPUs (2.10\,GHz). Each LightGBM process was
allocated 4 CPU cores by Nextflow and run with 4 threads
(\texttt{--n\_threads 4}) with LightGBM 4.6.0. The CNN was trained on one
NVIDIA A100 GPU with PyTorch 2.5.1 in an Apptainer container.

\subsection{Beagle, Minimac4 and best-tag-SNP baselines}
\label{sec:tagsnp}
For each held-out fold, Beagle 5.4 (version 29Oct24.c8e)~\citep{browning2018beagle5} imputed SVs using the remaining 880
samples as the reference panel, with \texttt{gp=true}, \texttt{ap=true}
and the GRCh38 genetic maps provided by the Beagle authors, and default
values for every other parameter. We kept version 5.4 because Noyvert et
al.~\citep{elife2025svpanel} used it for the leave-one-out tests of the panel, which
keeps our Beagle results comparable to theirs. Minimac4~\citep{das2016minimac4}
v4.1.6 (\url{https://github.com/statgen/Minimac4}) imputed the same folds after the reference panel of each fold was
compressed to the MSAV format, using the same genetic maps. For both
tools, predicted dosages were taken from the \texttt{DS} field of the
imputed VCF. To test whether the trained models capture more than simple local LD, we included a
model-free baseline. For each SV, we searched the same flanking window as
LightGBM, up to $\texttt{n\_each\_side}$ short variants on each side of
the SV position (Section~\ref{sec:lightgbm-methods}). We selected the one
with the highest absolute correlation to the SV dosage in the training
samples and used its genotype directly as the prediction for the held-out
samples, or 2 minus its genotype when the correlation was negative. We
report this baseline at $\texttt{n\_each\_side}=1000$, the widest window
tested for LightGBM, so that it chooses from at least as many flanking
variants as any LightGBM configuration had.

\subsection{Whole-chromosome CNN}
\label{sec:cnn}
For each chromosome, we trained one CNN (SNP2SV-CNN, called the CNN below) that takes one phased haplotype
as input and predicts the alternative allele of every SV on that
haplotype. The input is a sequence over all short variants of the chromosome
(61,977 on chromosome 1) with two channels. The first channel encodes the allele ($+1$
alternative, $-1$ reference), and the second the standardized logarithm
of the distance to the previous SNP. The network is a one-dimensional U-Net, in which a stem convolution
(kernel 7, 32 channels) is followed by four residual stages, each halving
the resolution by max pooling, with 32, 64, 128 and 256 channels, and two
upsampling stages that concatenate the encoder features at 1/8 and 1/4 of
the input resolution (128 channels). Each residual block has two
convolutions (kernel 7) with batch normalization and GELU activations.
Each SV has its own linear output head, which reads the 128 features of
the 1/4-resolution map at the bin containing the first SNP at or after the
SV position and returns one logit. The head bias was initialized to the logit of the alternative
allele frequency of the SV in the training haplotypes. The dosage of a
sample was the sum of the predicted probabilities of its two haplotypes,
as for LightGBM haplotype classification. The panel has no missing
genotype, so the CNN never met one in training. A variant that is missing
in a new cohort takes the value 0 in the allele channel, which is the
value that the model already reads for the inputs hidden at random during
training.

The model was trained with binary cross-entropy averaged over SVs and haplotypes, the
AdamW optimizer (learning rate $10^{-3}$, weight decay 0.05), a one-cycle
learning-rate schedule over 100 epochs, batches of 32 haplotypes,
gradient clipping at 1.0 and bfloat16 mixed precision. To regularize the
model, $10\%$ of input alleles were hidden at random in each step, and
dropout was applied in the residual blocks (0.1) and before the output
heads (0.2). Within each of the 10 cross-validation folds, we first
trained on eight folds and stopped early on the ninth (patience 10
epochs) to choose the number of epochs. We then retrained on all nine
non-held-out folds for the median best epoch over the 10 folds (20 epochs
on both chromosomes) and predicted the held-out fold. We trained two
further variants with the same procedure. A simpler encoder reads the
1/16-resolution map without upsampling and tests whether the decoder of the
U-Net helps. A phase-free variant reads unphased genotypes and predicts
the three SV genotypes, for cohorts that cannot be phased. Supplementary
Methods~1 describes them in detail.

\subsection{Per-SV LightGBM}
\label{sec:lightgbm-methods}
For each SV, we used as features the short variants within a window of up
to a predefined number of them on each side of the SV
(\texttt{n\_each\_side}). The window is counted from the start position of
the SV, so a variant inside the span of the SV counts as a right-hand
neighbour, and a side with too few variants is filled from the other
side. LightGBM can handle missing values natively; we instead replaced a
missing genotype with the column mean of the training samples, and in a
new cohort missing calls are filled with the same training means rather
than recomputed. We trained two strategies,
dosage regression (SNP2SV-LightGBM-dosage) and haplotype classification
(SNP2SV-LightGBM-haplo). In the dosage strategy, one
\texttt{LGBMRegressor} per SV predicted the diploid dosage of the SV as a
continuous value, clipped to $[0,2]$, not as one of 0, 1 and 2. In
the haplotype strategy, one \texttt{LGBMClassifier} per SV was trained on
the SV allele (0 or 1) of both haplotypes of every training sample, which
doubled the training rows to $2\times N_{\text{train}}$. Each held-out
haplotype was then predicted separately, and dosage was reconstructed as
$P(h_1{=}\text{alt}) + P(h_2{=}\text{alt})$, clipped to $[0,2]$.  For both strategies,
\texttt{n\_estimators} was selected by early stopping (30 rounds, at most
500 trees) on an 80/20 split of the training data and the model was then
refit on all training data. Both strategies used 31 leaves per tree. The
dosage strategy used a learning rate of 0.1 and at least
$\max(5, n/20)$ samples per leaf, with 100 trees when fewer than 50
training samples were available. The haplotype strategy used a learning
rate of 0.05 and at least $\max(10, n/100)$ haplotypes per leaf, with 200
trees when fewer than 100 training haplotypes were available or a split
lacked one of the two alleles; when the SV was monomorphic in the training
haplotypes, the observed allele was predicted. We evaluated
$\texttt{n\_each\_side} \in \{10,25,50,100,200,500,1000\}$ and report
$\texttt{n\_each\_side}=50$, which was the most accurate window in every
MAF bin and on both chromosomes (Supplementary Figure~\ref{fig:ablation}
and Supplementary Methods~2).

\subsection{Tuned LightGBM haplotype classification}
\label{sec:tuned}
To test whether hyperparameter tuning improves LightGBM on common SVs
(MAF~$\ge5\%$), we additionally tuned the haplotype strategy for each of
these SVs. For each SV, we ran a random search
over 20 configurations of the learning rate, the number of leaves per
tree, the fractions of features and samples used for each tree, the
strength of L1 and L2 regularization, and the minimum number of samples
per leaf. All configurations were scored on
the same 80/20 split of the training haplotypes of the fold, and the best
one was refit on all training haplotypes. Held-out SV genotypes were not
available to this process, because every SV record is removed from the
held-out target VCF before the training script reads it. The MAF filter
was computed from the \texttt{AC}/\texttt{AN} tags of the reference VCF of
each fold, which \texttt{bcftools} recomputes over the 880 training
samples ($\mathrm{AN}=1{,}760$), so no information from held-out samples
entered at any stage. 

\subsection{STICI}
\label{sec:stici}
To compare the CNN with a deep learning imputation method trained on the
same panel, we ran STICI~\citep{mowlaei2025stici} (version 1.1), a
transformer that is trained on a reference panel and then imputes a
target cohort without the panel. For each of the 10 folds of the CNN,
STICI was trained on the SNPs and SVs of the nine training folds and
imputed the SVs of the held-out samples from their short variants. We used
the default settings of its command line, including early stopping with
a patience of 35 epochs. STICI split chromosome 1 (70,209 variants) into
12 chunks of 6,144 variants and trained one model per chunk on one
NVIDIA A100 GPU. Because training took 254 GPU hours for the 10 folds of
chromosome 1, we ran STICI on chromosome 1 only.

\subsection{Phasing of the target cohort}
\label{sec:rephase}
The CNN and LightGBM haplotype classification read phased haplotypes, so a
new cohort must be phased before
imputation. To test both models on a phase that a real cohort would have, we
phased the short variants of the held-out samples of chromosomes 1 and 2 again,
separately from the training samples and without the SVs. For each of the 10 folds of the
CNN, Beagle 5.4~\citep{browning2021beagle5} phased the unphased genotypes
of the 88 or 89 held-out samples together with a background cohort,
using only the genetic map and no reference panel. The background cohort
held 1{,}632 samples of the 1000 Genomes Project 30x
release~\citep{byrskabishop2022highcoverage}. These were the 2{,}504 unrelated
samples of the project, excluding the 835 panel samples among them and the
parents and children of panel samples. The background took
its genotypes from the 30x calls at the array sites with the same alleles,
and the held-out samples kept their panel genotypes. The trained CNN of each fold then predicted the rephased
held-out samples, with no retraining. We compared the new phase with the
panel phase by the switch error rate, the fraction of intervals between
adjacent heterozygous sites of a sample at which the two phases disagree.
Both models summed the two haplotype predictions into a dosage, which was
scored against the unphased panel dosage. We compared the mean $r^2$ of
each model with the new phase and with the panel phase, and tested the
per-SV $r^2$ of the rephased CNN against that of the phase-free CNN by a
paired Wilcoxon signed-rank test on common SVs.
To check that the new phase was accurate, we used the held-out samples
that were a parent in a trio of the 30x release. The genotypes of the child
and the spouse showed which allele the parent passed on at each
heterozygous site, which gave a true phase that depended on neither
phasing. We counted the switch errors of the panel phase and of the new
phase against this true phase.

For LightGBM haplotype classification, untuned and tuned, with 50 SNPs on
each side, we trained one model per SV on the training samples of each of
the same 10 folds. Each model predicted the held-out samples once with the
panel phase and once with the new phase. We compared the two phases of each
LightGBM model in the same way.

\subsection{Evaluation metrics}
\label{sec:metrics}
The primary metric was the Pearson $r^2$ between the predicted and the
true unphased dosage of an SV, that is its number of alternative alleles,
computed per SV across all 888 out-of-fold predictions, consistent
with our previous imputation
studies~\citep{nguyen2021tagsnp,nguyen2022lmtag,nguyen2022scireports,nguyen2025lowcoveragewgs}.
SVs were grouped into three minor allele frequency (MAF) bins based on the
\texttt{AC}/\texttt{AN} tags of the panel. Every bin is closed on the left
and open on the right, so rare SVs have MAF~$<1\%$, low-frequency SVs
$1\%\le$~MAF~$<5\%$ and common SVs MAF~$\ge5\%$. Common SVs are 2,214 of
the 8,232 SVs of chromosome 1 ($27\%$), 2,545 of the 8,708 of chromosome 2
($29\%$) and 31,754 of the 107,445 of the whole panel ($30\%$). Pearson $r^2$ is undefined when the
true or predicted dosage of an SV has zero variance across the evaluated
samples, for example when the SV is monomorphic in these samples; such SVs
were excluded from bin means, and Table~\ref{tab:common-sv} gives the
exact counts for common SVs. We also computed dosage $R^2$ (DR2, Browning
formula) for Beagle and Minimac4 from their \texttt{GP} posteriors, only
as a check against the accuracy reported for the
panel~\citep{elife2025svpanel} and not to compare these tools with the
trained models. Paired differences in per-SV $r^2$ were tested with the
two-sided Wilcoxon signed-rank test on SVs with a defined $r^2$ for every
method. Because SVs in LD are not independent, we repeated each test on
1\,Mb blocks, with the median per-SV difference of a block as one
observation.

\section{Results}
\label{sec:results}

\subsection{Accuracy across allele frequencies}
\label{sec:common}

\begin{figure*}[t]
\centering
\includegraphics[width=0.95\linewidth]{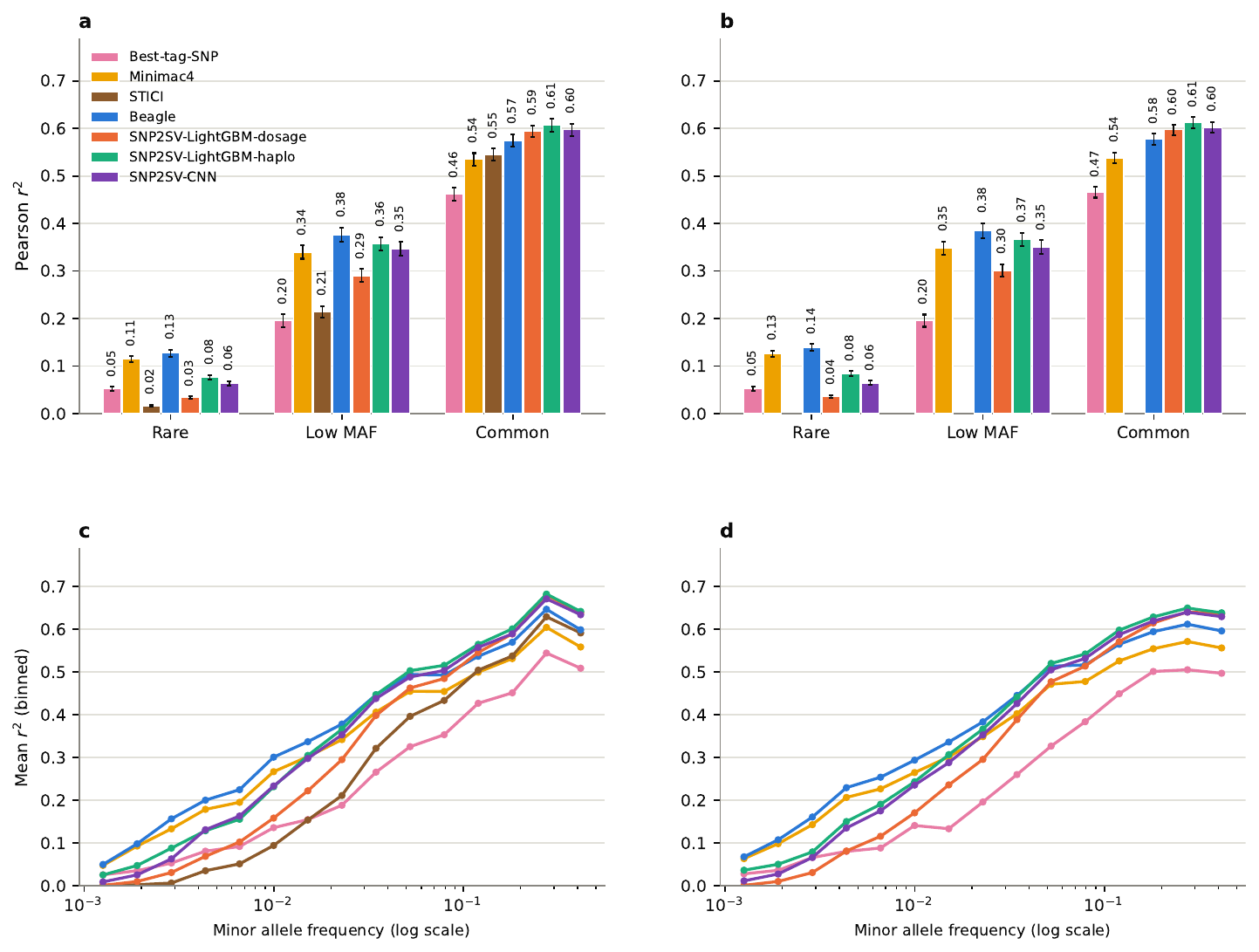}
\caption{Imputation accuracy by minor allele frequency (MAF) for SNP2SV-CNN,
Beagle 5.4, Minimac4 4.1.6, SNP2SV-LightGBM ($\texttt{n\_each\_side}=50$), the
best-tag-SNP baseline ($\texttt{n\_each\_side}=1000$) and STICI 1.1. (a, b) Mean
Pearson $r^2$ within MAF bins (rare MAF~$<1\%$, low $1\%\le$~MAF~$<5\%$,
common MAF~$\ge5\%$) for chr1 and chr2; error bars are 95\% bootstrap
intervals of the mean (1,000 resamples of SVs). (c, d) Mean Pearson $r^2$ over continuous MAF
(log-binned) for chr1 and chr2. STICI was run on chr1 only. LightGBM
haplotype classification and the CNN are the most accurate methods for
common SVs, and Beagle for rare and low-frequency SVs.}
\label{fig:headline}
\end{figure*}

We first compared the methods across allele frequencies
(Figure~\ref{fig:headline}), which uses every SV with a defined $r^2$ for
each method. For common SVs, LightGBM haplotype classification and the CNN
were the most accurate methods on both chromosomes
(Section~\ref{sec:results-common}). For low-frequency SVs, LightGBM haplotype
classification ($0.357$ and $0.366$) and the CNN ($0.347$ and $0.350$) were
slightly above Minimac4 ($0.340$ and $0.348$) but below Beagle ($0.376$ and
$0.385$). For rare SVs, Beagle and Minimac4 were the most accurate,
followed by LightGBM haplotype classification ($0.076$ and $0.084$) and the
CNN ($0.064$ on both chromosomes). When MAF was treated as continuous, $r^2$
increased with frequency for every method. On both chromosomes, LightGBM
haplotype classification overtook Beagle between $3$ and $5\%$ MAF, and the
CNN between $5$ and $8\%$ MAF (Figure~\ref{fig:headline}c and d).

\subsection{Paired comparison on common SVs}
\label{sec:results-common}

\begin{table}[t]
\caption{Mean Pearson $r^2$ on common SVs (MAF~$\ge5\%$), restricted to the SVs that every method scored for all 888 samples (chr1 $n=2{,}182$ of 2,214; chr2 $n=2{,}503$ of 2,545). The SVs left out are 31 on chr1 and 41 on chr2 that tuned LightGBM scored on fewer than 888 samples, because its MAF filter runs per fold, and 1 on each chromosome with an undefined $r^2$ for the tag-SNP baseline. Standard errors in parentheses, from 1,000 bootstrap resamples of SVs. LightGBM at $\texttt{n\_each\_side}=50$; tag-SNP baseline at $1000$. Tuned LightGBM is described in Section~\ref{sec:tuned}. STICI 1.1 was run on chr1 only, because of its computational cost (254 GPU hours for 10 folds; Section~\ref{sec:stici}).\label{tab:common-sv}}
\centering
\begin{tabular}{lcc}
\toprule
Method & chr1 $r^2$ & chr2 $r^2$ \\
\midrule
Best-tag-SNP          & 0.464 (0.007) & 0.468 (0.006) \\
Minimac4              & 0.537 (0.007) & 0.539 (0.006) \\
STICI                 & 0.548 (0.007) & -- \\
Beagle                & 0.577 (0.007) & 0.579 (0.006) \\
SNP2SV-LightGBM-dosage & 0.597 (0.006) & 0.599 (0.006) \\
SNP2SV-CNN            & 0.600 (0.007) & 0.603 (0.006) \\
SNP2SV-LightGBM-haplo & 0.609 (0.007) & 0.613 (0.006) \\
SNP2SV-LightGBM-haplo, tuned & \textbf{0.612} (0.007) & \textbf{0.617} (0.006) \\
\bottomrule
\end{tabular}
\end{table}

\begin{figure}[t]
\centering
\includegraphics[width=0.95\linewidth]{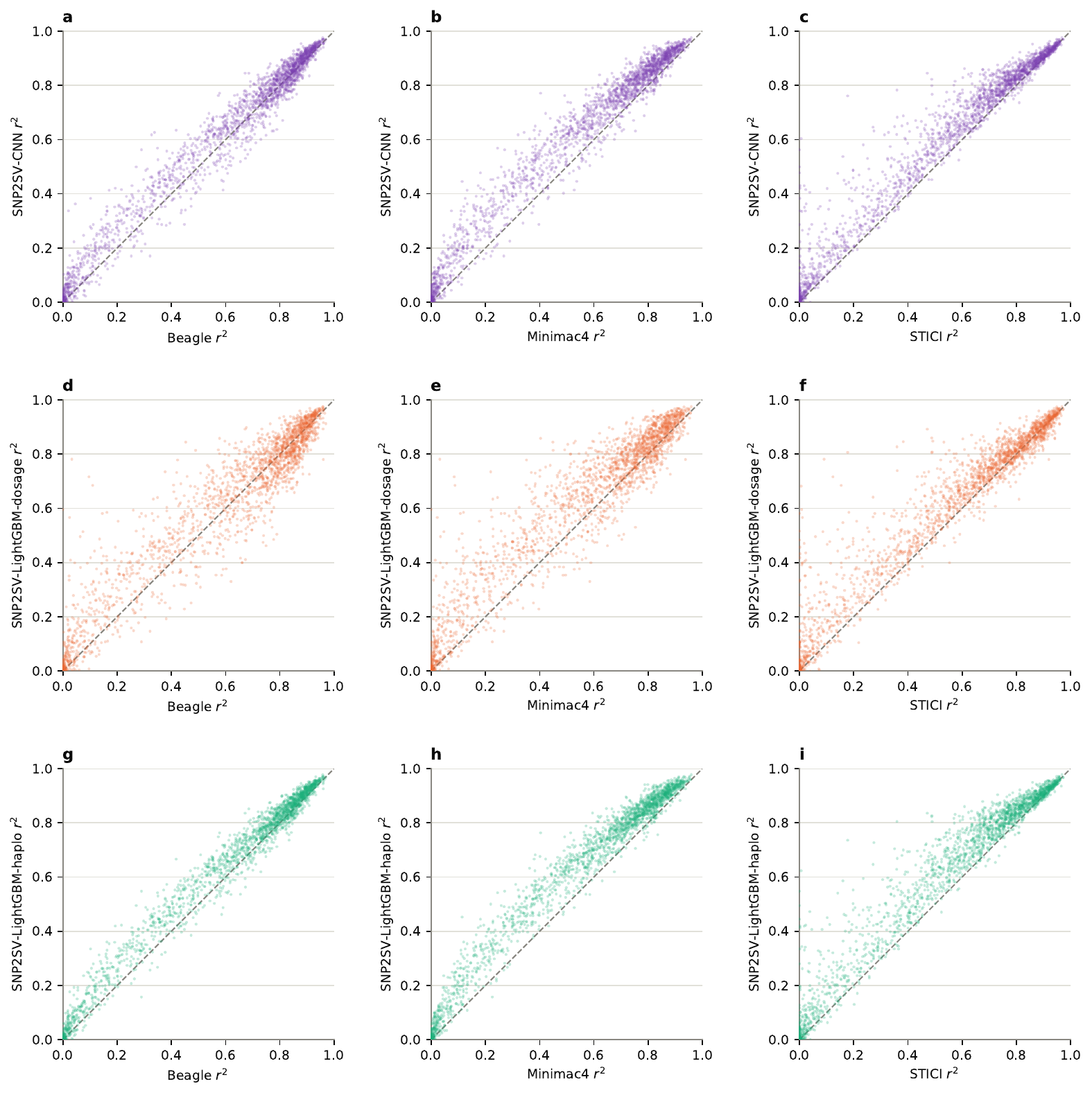}
\caption{Per-SV Pearson $r^2$ of SNP2SV-CNN (a to c), SNP2SV-LightGBM dosage
regression (d to f) and SNP2SV-LightGBM haplotype classification (g to i)
against Beagle 5.4, Minimac4 4.1.6 and STICI 1.1 for the common SVs of chr1, on the matched
set of Table~\ref{tab:common-sv} ($n=2{,}182$). LightGBM at
$\texttt{n\_each\_side}=50$. Supplementary Figure~\ref{fig:common-chr2}
shows chr2, where STICI was not run. The dashed line marks equal accuracy.
The SNP2SV model was more accurate than the baseline for $69$, $90$ and
$89\%$ of SVs (a to c), $60$, $78$ and $79\%$ (d to f) and $81$, $95$ and
$90\%$ (g to i).}
\label{fig:common-cnn}
\end{figure}

Table~\ref{tab:common-sv}, Figure~\ref{fig:common-cnn}, Supplementary
Table~\ref{tab:cnn-variants} and every paired comparison on chr1 and chr2
use one matched set of common SVs. This set holds the common SVs that the
tag-SNP baseline, Beagle 5.4, Minimac4 4.1.6, the CNN and the three LightGBM
models scored for all 888 samples, 2,182 on chr1 and 2,503 on chr2. STICI
1.1 ran on chr1 only and scored every SV of the chr1 set. On this set, tuned
LightGBM haplotype classification was the most accurate method (mean
$r^2=0.612$ on chr1 and $0.617$ on chr2), followed by untuned LightGBM
haplotype classification ($0.609$ and $0.613$), the CNN ($0.600$ and
$0.603$) and LightGBM dosage regression ($0.597$ and $0.599$;
Table~\ref{tab:common-sv}). All four were more accurate than Beagle
($0.577$ and $0.579$), Minimac4 ($0.537$ and $0.539$) and the tag-SNP
baseline ($0.464$ and $0.468$), so the trained models capture more than the
local LD signal of a single best SNP. Of the CNN variants, the encoder
without upsampling reached $0.593$ and $0.596$ and the phase-free CNN
$0.571$ and $0.572$, both below the U-Net (Supplementary
Table~\ref{tab:cnn-variants}).

The CNN was more accurate than Beagle for most SVs (Figure~\ref{fig:common-cnn}
and Supplementary Figure~\ref{fig:common-chr2}), with mean paired differences
of $+0.0228$ on chr1 and $+0.0249$ on chr2 (medians $+0.0170$ and
$+0.0199$). The CNN was more accurate for 1,509 of
2,182 SVs on chr1 and 1,777 of 2,503 SVs on chr2, and the shift was
significant on both chromosomes ($P=2.6\times10^{-92}$ and
$P=6.3\times10^{-108}$, two-sided Wilcoxon signed-rank test). The tests on
1\,Mb blocks gave the same conclusions. The CNN was ahead of Beagle in 190
of 229 blocks on chr1 and 198 of 242 on chr2 ($P=7.8\times10^{-27}$ and
$P=3.0\times10^{-26}$), and the comparisons with LightGBM below also held
on blocks.

LightGBM haplotype classification was slightly more accurate than the CNN,
with mean paired differences of $+0.0097$ and $+0.0098$ (LightGBM minus
CNN; medians $+0.0070$ and $+0.0067$). LightGBM was more accurate for 1,467
of 2,182 SVs ($67\%$) on chr1 and 1,699 of 2,503 ($68\%$) on chr2
($P=4.8\times10^{-85}$ and $P=9.8\times10^{-88}$), and in 195 of 229 and 214
of 242 blocks ($P=1.8\times10^{-30}$ and $P=2.3\times10^{-31}$). However, the
two methods differed by less than 0.05 for 2,040 of 2,182 common SVs on chr1
and 2,322 of 2,503 on chr2 ($93\%$ on both). LightGBM was more accurate by
more than 0.05 for 119 and 152 SVs ($5\%$ and $6\%$), and the CNN for 23 and
29 SVs (about $1\%$).

Per-SV hyperparameter tuning (Section~\ref{sec:tuned}) raised the accuracy
of LightGBM further (Supplementary Figure~\ref{fig:tuned}). Tuned LightGBM
was more accurate than Beagle for 1,793 of 2,182 ($82\%$) and 2,079 of 2,503
($83\%$) SVs (mean paired differences $+0.0355$ and $+0.0387$;
$P=8.6\times10^{-218}$ and $P=1.1\times10^{-258}$), and in 222 of 229 and 234
of 242 blocks ($P=1.0\times10^{-38}$ and $P=1.8\times10^{-38}$). It was also
more accurate than the CNN for 1,684 ($77\%$) and 1,947 ($78\%$) SVs (mean
paired differences $+0.0128$ and $+0.0138$; $P=1.9\times10^{-164}$ and
$P=1.0\times10^{-192}$), and in 223 of 229 and 228 of 242 blocks
($P=1.3\times10^{-37}$ and $P=4.8\times10^{-39}$). Thus, both trained models
were more accurate than Beagle and Minimac4 for most common SVs, and per-SV
LightGBM was more accurate than the CNN by about 0.01 in mean $r^2$.

On chr1, we also compared the CNN with the transformer STICI
(Section~\ref{sec:stici}), trained on the same 10 folds. On the 2,182 common
SVs of Table~\ref{tab:common-sv}, STICI reached a mean $r^2$ of 0.548. The
CNN was more accurate than STICI for 1,942 of these SVs ($89\%$;
Figure~\ref{fig:common-cnn}c), with a mean paired difference of $+0.052$
(median $+0.033$; $P<10^{-300}$, two-sided Wilcoxon signed-rank test). Beagle
and LightGBM haplotype classification were also more accurate than STICI
(mean paired differences $+0.029$ and $+0.061$; $P=5.9\times10^{-40}$ and
$P<10^{-300}$), and STICI was more accurate than Minimac4 ($+0.011$;
$P=2.6\times10^{-23}$). For low-frequency and rare SVs, STICI reached a mean
$r^2$ of 0.214 and 0.017, below the CNN and Beagle
(Figure~\ref{fig:headline}a).

We then ran the CNN, Beagle and Minimac4 on the other 20 autosomes with
the same fold designs and settings (Supplementary
Table~\ref{tab:genome-wide}). Across the 31,754 common SVs of all 22
autosomes, the mean $r^2$ was 0.595 for the CNN, 0.571 for Beagle and
0.532 for Minimac4. The CNN was more accurate than Beagle on every
chromosome, with mean paired differences from $+0.018$ to $+0.037$, and
for 22,336 of the 31,754 SVs ($70\%$; $P<10^{-300}$, two-sided Wilcoxon
signed-rank test). As on chr1 and chr2, Beagle remained more accurate for
rare and low-frequency SVs (mean $r^2$ 0.133 and 0.383, compared with
0.065 and 0.358 for the CNN).

\subsection{Accuracy by SV type}
\label{sec:svtype}

\begin{figure*}[t]
\centering
\includegraphics[width=0.95\linewidth]{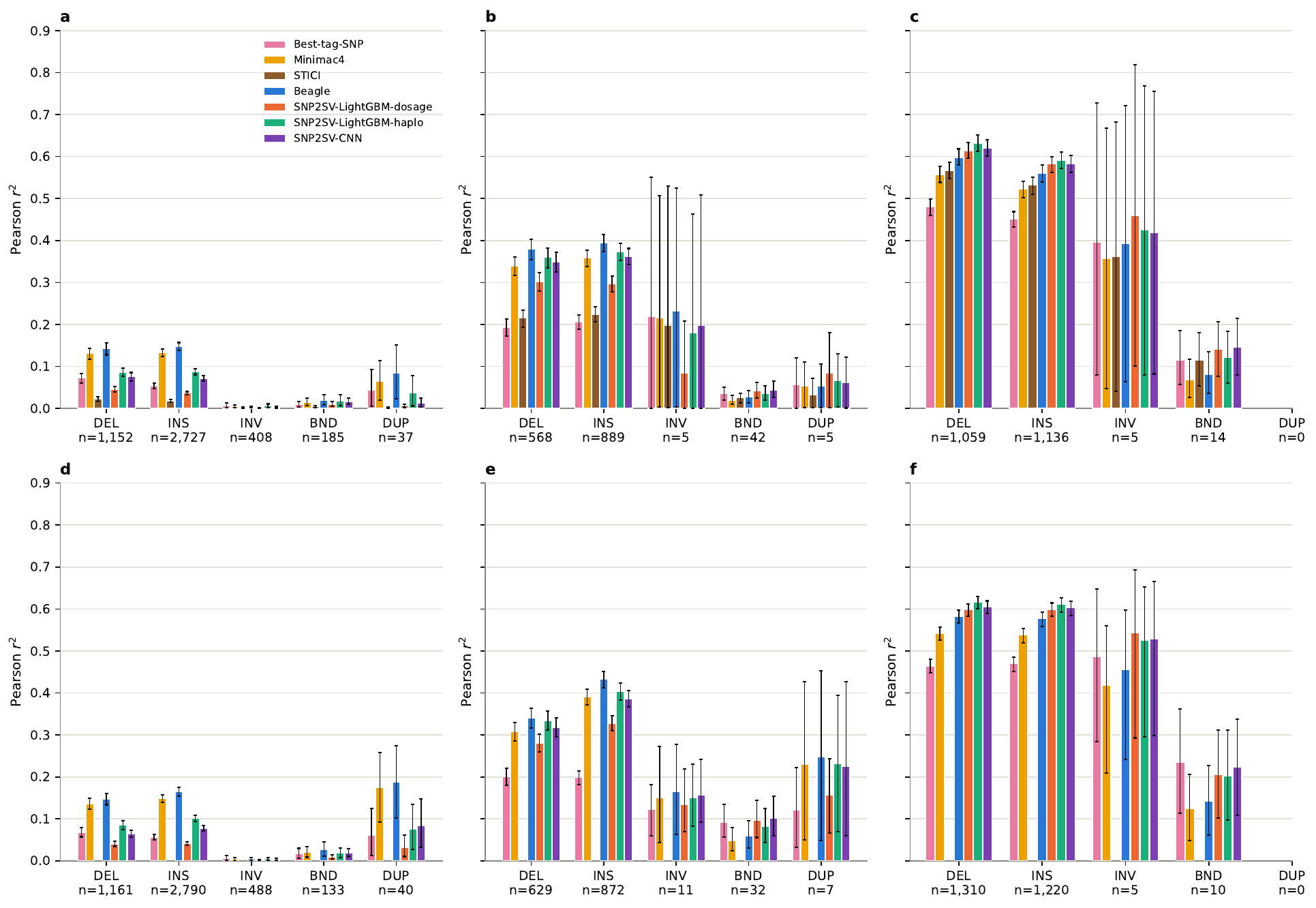}
\caption{Pearson $r^2$ by SV type for rare, low-frequency and common SVs
(columns) on chr1 (a to c) and chr2 (d to f), with Beagle 5.4, Minimac4 4.1.6, STICI 1.1, the tag-SNP baseline, the CNN and
both LightGBM strategies on chr1 and all but STICI on chr2
(LightGBM at $\texttt{n\_each\_side}=50$). DEL, deletion; INS,
insertion; INV, inversion; BND, breakend; DUP, duplication. Sniffles2
reports as a breakend a junction between two distant positions of the
genome, such as a translocation. The panel stores breakends as symbolic
alleles without the partner position, so we could not tell which of them
are translocations. Deletions and
insertions make up $92\%$ of SVs. Error bars are 95\% bootstrap intervals of
the mean, and the number under each SV type is its count of SVs with a
defined $r^2$. Each chromosome has only 5 common
inversions and 14 (chr1) and 10 (chr2) common breakends. No duplication in
this panel is common.}
\label{fig:svtype}
\end{figure*}

Averaged over all frequencies, deletions and insertions, which make up
$92\%$ of SVs, were imputed reasonably by every method, whereas
inversions and breakends appeared nearly unimputable ($r^2\le0.03$ on
chr1 and $\le0.05$ on chr2). Stratifying by MAF showed that this pattern
is largely confounded by frequency (Figure~\ref{fig:svtype}). Most
inversions and duplications in this panel are rare, and common inversions
reached $r^2=0.36$ to $0.46$ on chr1 and $0.42$ to $0.54$ on chr2,
approaching deletions ($0.48$ to $0.63$ and $0.46$ to $0.62$), although
each chromosome had only 5 common inversions. Breakends remained the
hardest type even at common frequency ($r^2=0.07$ to $0.15$ and $0.12$
to $0.24$ across methods), and no duplication was common, so a
frequency-matched comparison was not possible for duplications. Among
common deletions and insertions, LightGBM haplotype classification was
the most accurate method on both chromosomes ($r^2=0.631$ and $0.591$ on
chr1 and $0.617$ and $0.612$ on chr2), followed by the CNN ($0.620$ and
$0.583$, and $0.605$ and $0.603$), LightGBM dosage regression ($0.614$ and
$0.582$, and $0.598$ and $0.599$) and Beagle ($0.598$ and $0.561$, and
$0.583$ and $0.577$). Method rankings within the common inversion and breakend groups
rest on very few SVs and their 95\% intervals overlap for every method
(Figure~\ref{fig:svtype}), so we do not interpret them (see Limitations).

\subsection{Accuracy across ancestries}
\label{sec:superpop}

\begin{table}[t]
\caption{Mean Pearson $r^2$ on common SVs by superpopulation of the
held-out sample, with MAF recomputed within each superpopulation (chr1
and chr2 combined; IGSR labels, all 888 samples assigned).\label{tab:superpop}}
\centering
\begin{tabular}{lccccc}
\toprule
Method & AFR & AMR & EAS & EUR & SAS \\
\midrule
Beagle          & 0.488 & 0.592 & 0.546 & 0.592 & 0.549 \\
Minimac4        & 0.439 & 0.557 & 0.502 & 0.560 & 0.510 \\
SNP2SV-LightGBM-haplo & \textbf{0.499} & \textbf{0.628} & \textbf{0.583} & \textbf{0.628} & \textbf{0.585} \\
SNP2SV-CNN      & 0.476 & 0.622 & 0.579 & 0.621 & 0.580 \\
\bottomrule
\end{tabular}
\end{table}

We next stratified held-out predictions by superpopulation, recomputing
MAF within each group so that frequencies were matched
(Table~\ref{tab:superpop}). Differences between ancestries were larger
than differences between methods. For each method, $r^2$ varied by 0.10
to 0.15 across ancestries, whereas the largest difference between methods
within any single ancestry was 0.081. AFR was the hardest group for every
method, even though it contributed the most samples (241 of 888),
consistent with shorter LD blocks making SNPs less informative. LightGBM
haplotype classification was the most accurate method in all five
ancestries. The CNN was second in AMR, EAS, EUR and SAS, whereas in AFR
Beagle was second ($0.488$) and the CNN third ($0.476$).

\subsection{Accuracy with target samples phased separately from the training samples}
\label{sec:rephase-results}

We next tested whether the CNN and LightGBM depended on the joint phase of
the panel
(Section~\ref{sec:rephase}). The phase that Beagle inferred for the separately
phased samples differed from the panel phase at 10.7\% and
10.4\% of heterozygous intervals on chromosomes 1
and 2. Nevertheless, the CNN lost no accuracy. For the
2{,}182 and 2{,}503 common SVs, the mean
$r^2$ was 0.614 and 0.618
with the new phase, compared with 0.600 and
0.603 with the panel phase. Low-frequency SVs
(0.383 and 0.387, compared with
0.347 and 0.350) and rare SVs
(0.075 and 0.078, compared
with 0.064 and 0.064) lost no accuracy either.
The rephased CNN remained more accurate than the phase-free CNN
(0.571 and 0.572) for
82\% and 83\%
of common SVs ($P<10^{-194}$ and
$P<10^{-246}$).
The new phase was accurate. Against the trio phase of
415 parents, it had fewer switch errors than the panel
phase (4.4\% and 4.1\%, compared with
10.1\% and 10.0\% on chromosomes
1 and 2), and it had the lower rate for every parent. The joint phasing of the panel therefore did not inflate the
accuracy of the CNN.

LightGBM haplotype classification also lost no accuracy with the new phase.
On the 10 folds of the CNN and the same common SVs, untuned LightGBM
reached a mean $r^2$ of 0.611 and
0.618 with the new phase, compared with
0.606 and 0.609
with the panel phase. Tuned LightGBM reached
0.616 and 0.622,
compared with 0.610 and
0.614.

\subsection{Model size and training time}
\label{sec:cost}

The CNN for chromosome 1 had 2.85 million parameters and that for
chromosome 2 had 2.91 million. Of these, 1.78 million belong to the shared
network on both chromosomes. This network is fully convolutional, so the
number of input SNPs sets only the length of the sequence it reads and not
its number of parameters. Each SV adds an output head of 129 parameters
(128 weights and a bias), so the 8,232 heads of chromosome 1 account for
1.06 million ($37\%$) of its parameters and the 8,708 heads of chromosome 2
for 1.12 million. The size of the model is therefore set by the number of
SVs that it predicts. A model with the same heads for one million SNPs
would need about 129 million head parameters. A whole chromosome of SVs is
served by one model of about 11\,MB in 32-bit floating point. The memory
and time of a forward pass, unlike the number of parameters, grow with the
number of input SNPs. Training one chromosome model for
20 epochs on about 800 samples took 1.8 minutes on one NVIDIA A100 GPU,
and 2.0 minutes with the prediction of the held-out samples. Per-SV LightGBM
instead requires 8,232 separate models for chromosome 1, one for
each SV, an approach that would not scale to the millions of SNPs of a
chromosome. Supplementary Table~\ref{tab:compute} gives the wall time and
the peak memory of every method on chr1 and chr2. No method needed more
than 6.2\,GB of memory for one fold, and the CNN needed 1.7\,GB of host
memory.

\subsection{Validation of the Beagle implementation}

Our Beagle mean Pearson $r^2$ across all SVs was $0.293$ on chr1 and
$0.311$ on chr2, much lower than the mean
$r^2=0.538$ that Noyvert et al.~\citep{elife2025svpanel} reported for
Beagle leave-one-out cross-validation across about 107,000 SVs (their
Methods and Supplementary Table 9). However, the two numbers measure
different quantities. Noyvert et al.\ computed their $r^2$ ``from allele
probabilities produced by Beagle v5.4,'' a model-based
estimate~\citep{browning2009unified,das2018genotypeimputationreview} in the same family as
DR2, rather than a correlation with observed genotypes. In our runs, DR2
for the same predictions was $0.559$ on chr1 and $0.590$ on chr2, above
the empirical $r^2$. Our own predictions show where the gap arises. DR2
exceeded the empirical $r^2$ most for rare SVs ($0.412$ against $0.127$ on
chr1 and $0.443$ against $0.139$ on chr2) and least for common SVs
($0.806$ against $0.575$ and $0.815$ against $0.578$), and rare SVs make up
more than half of the SVs. Our DR2 is therefore the value comparable to
their $0.538$, and the two agree closely, which supports our Beagle
implementation. Their leave-one-out design used 887 reference samples and
ours 880, a difference too small to explain the gap.

\section{Discussion}
\label{sec:discussion}

We present SNP2SV, an approach that formulates SV imputation from array
data as a supervised learning task, and showed that models trained once on a long-read SV
reference panel impute common SVs without access to the panel at
inference. For common SVs (MAF~$\ge5\%$), both trained models were more
accurate than Beagle 5.4 and Minimac4 4.1.6. Tuned per-SV LightGBM was more accurate
than Beagle for about $82\%$ of SVs and than Minimac4 for about $95\%$, and
the CNN for about $70\%$ and $90\%$ of SVs on both chromosomes. For rare and low-frequency SVs, Beagle remained more
accurate, suggesting that the reference panel carries information about
rare haplotypes that our models did not
capture. Nevertheless, the common-SV regime is of direct practical
relevance, since common SVs are the variants that GWAS are best powered to
detect. The two fold designs also differ in the training data. Each CNN
trained on 799 or 800 samples, whereas Beagle, Minimac4 and LightGBM
trained on 880 samples in every fold. The comparison therefore favoured
these methods over the CNN, and this difference may explain part of the
small gap between the CNN and LightGBM.

The two trained models therefore offer a choice of deployment rather
than one best method. Per-SV LightGBM was more accurate than the CNN by
about 0.01 in mean $r^2$, and the two differed by less than 0.05 for
$93\%$ of common SVs. The CNN is simpler to deploy, because a single model
per chromosome replaces thousands of per-SV models, and a new cohort needs
one forward pass per haplotype rather than one prediction per SV and
model. Users can therefore choose per-SV LightGBM for the highest accuracy
or the CNN for the simplest deployment. Reference-free imputation itself is not
unique to SVs, as several deep learning SNP imputation methods report the
same property~\citep{dias2022refimpute,duong2023grud,kojima2024twostage,kojima2020rnnimp}.
Our work therefore extends this strategy to SVs. A chromosome of this
panel carries several thousand SVs, whereas sequencing panels carry
millions of SNPs per chromosome. A model that predicts every SV of a
chromosome therefore needs several thousand outputs, which one network of
about 2.9 million parameters covers.
We also compared the CNN with STICI 1.1~\citep{mowlaei2025stici}, a
transformer that imputes every variant of a panel and, once trained, also
needs no reference panel. With its default settings, STICI was less
accurate than the CNN for $89\%$ of common SVs on chromosome 1, and also
less accurate for rare and low-frequency SVs. Its training took about 25
GPU hours per fold, compared with about two minutes for the CNN, so we
ran it on chromosome 1 only. A larger general-purpose architecture
therefore did not improve the imputation of SVs from short variants in
this panel.

In the AFR group, the CNN was less accurate than Beagle ($0.476$
against $0.488$), whereas LightGBM was more accurate ($0.499$;
Table~\ref{tab:superpop}). We did not test the cause, but two are
plausible. African genomes have shorter LD blocks and more haplotype
diversity, and the CNN learns one shared network for all SVs and all
ancestries, of which AFR contributes 241 of the 888 samples. A per-SV
model instead fits only the short variants near one SV. Because per-SV
LightGBM reads the same short variants and was more accurate than Beagle
in AFR, the gap of the CNN more likely reflects its shared network than
its input. For diverse
cohorts, accuracy should therefore be checked per ancestry, and a larger
and more diverse training panel may close the gap.

The CNN requires the array genotypes of a new cohort to be phased, as
does LightGBM haplotype classification. This does not reintroduce the
need for a shared reference panel, for two reasons. First, only the array
SNPs of the cohort need to be phased, and many cohorts with genotype data
have already phased them, for example before SNP imputation. Second,
tools such as Beagle or SHAPEIT can phase a cohort using only its own
genotypes and a genetic map, a standard setup for cohorts of a few
thousand samples or more. When we phased the held-out samples in this
way, together with 1{,}632 unrelated samples, the CNN and
LightGBM haplotype classification lost no accuracy compared with the panel phase on chromosomes 1 and 2, and the new
phase had fewer switch errors against the trios
(Section~\ref{sec:rephase-results}).

A phase-free variant
of the CNN, which reads unphased genotypes and predicts the three SV
genotypes directly, reached $r^2=0.571$ and $0.572$ on common SVs, below
LightGBM dosage regression ($0.597$ and $0.599$), which also reads
unphased genotypes (Supplementary Table~\ref{tab:cnn-variants}). The encoder without upsampling was also
slightly less accurate than the U-Net, so the decoder adds a small gain.
Phase information improves the accuracy of the CNN by 0.03 in $r^2$ with
the panel phase and by 0.04 with the new phase, and is the better choice whenever phasing is
available. For a cohort that cannot be phased, LightGBM dosage regression
was the more accurate option in this panel.

\subsection{Limitations}

Our study has some limitations. First, the input is the fixed short variant set of the reduced
panel (Section~\ref{sec:panel}), so a cohort genotyped on a different
marker set would need a model trained on its own markers or on SNPs
imputed to a common marker set. A route that we
expect to suit most cohorts has two steps. Each array is first imputed
to a dense SNP reference panel, which most cohorts already do, and an SV
model then reads the imputed SNPs, which are the same for every array.
This resembles the design of Bai et al.~\citep{bai2026imputesv}, who
impute SVs from SNP data with a long-read reference panel. Second, a trained model
contains no genotypes, but we did not test whether it reveals
information about its training samples, for example through membership
inference attacks. Models trained on a panel with data-sharing
restrictions should therefore be shared only within the terms of that panel.
Other models derived from individual-level data are already shared without
that data, for example the pre-fit HIBAG classifiers for HLA
imputation~\citep{zheng2014hibag} and the polygenic score weights in the
PGS Catalog~\citep{lambert2021pgscatalog}. Third, we trained two CNN
designs and chose the U-Net on the same held-out predictions on which it
is reported, and apart from STICI we did not evaluate other
architectures or other per-SV model families. Fourth, all results come
from cross-validation within one panel, and we did not validate the models
in an independent cohort, because no array-genotyped cohort that we could
access has sequenced SV genotypes to score against.

\section{Conclusion}

Overall, SNP2SV frames SV imputation from array data as a supervised
learning task, which allows models trained once on a reference panel to impute common SVs
without access to the panel at inference. On chromosomes 1 and 2, tuned
per-SV LightGBM and a single CNN per chromosome were both more accurate
than Beagle 5.4 and Minimac4 4.1.6 for common SVs. Per-SV LightGBM
was slightly more accurate, whereas the CNN is simpler to deploy, so
users can choose the model that suits their setting. Across all 22 autosomes, the CNN was more
accurate than Beagle and Minimac4 for common SVs on every chromosome. For rare and
low-frequency SVs, LD-based imputation with a reference panel remains
preferable. In practice, this suggests a mixed strategy, using reference-free
models for common SVs where panel access is impractical and conventional
panel-based imputation elsewhere. Extending SNP2SV to other arrays and
validating it in an independent cohort are the natural next steps.

\section{Data availability}
The SV panel and the short variant genotypes used in this study are from
Noyvert et al.~\citep{elife2025svpanel}. The authors provide their
imputation panel through the OpnMe portal at
\url{https://opnme.com/genomiclens}.
SNP2SV is available at
\url{https://github.com/precimed/SNP2SV}.

\section{Competing interests}
O.A.A. has received speaker fees from Lundbeck, Janssen, BMS, Lilly and
Medice and is a consultant to Cortechs.ai and Precision Health. O.F. is a
consultant to Precision Health. The remaining authors declare that they
have no competing interests.

\section{Funding}
This work was supported by the Research Council of Norway (RCN; project
codes 223273, 248778, 324252, 324499, 326813, 335258), the K.G. Jebsen Foundation, the South-Eastern Norway Regional
Health Authority (2022-087, 2022-073), the EEA and Norway Grants
(EEA-RO-NO-2018-0573) and NordForsk (project 164218). Computational resources were provided by UNINETT
Sigma2, the National Infrastructure for High Performance Computing and
Data Storage in Norway (project code NN9114K).

\section{Author contributions}
Conceptualization: DTN, OF, AAS, OAA; Formal analysis: DTN; Software: DTN;
Visualization: DTN; Supervision: OF, OAA; Funding acquisition: OAA;
Writing, original draft: DTN; Writing, review and editing: all authors.

\section{Declaration of generative AI and AI-assisted technologies in the manuscript preparation process}
During the preparation of this work the authors used Claude (Anthropic) in
order to assist with writing analysis code and editing text. After using this
tool, the authors reviewed and edited the content as needed and take full
responsibility for the content of the published article.

\bibliographystyle{unsrtnat}
\bibliography{references}

\clearpage
\appendix
\renewcommand{\thefigure}{S\arabic{figure}}
\renewcommand{\thetable}{S\arabic{table}}
\setcounter{figure}{0}
\setcounter{table}{0}
\section*{Supplementary documents}

\subsection*{Supplementary Methods}

\paragraph{1. CNN variants.}
A simpler variant (ResNet-10) used the same stem
and four residual stages without the upsampling path, so its output heads
read the 256 features of the 1/16-resolution map (3.08 million parameters
for chr1). Trained in the same way (17 epochs, the median best epoch),
it was slightly less accurate than the U-Net on common SVs
(Table~\ref{tab:cnn-variants}). To remove the need for phased input, the
phase-free variant takes the unphased SNP genotypes of a sample, encoded
as a one-hot vector over 0, 1 and 2 copies of the alternative allele (all
zero when masked) plus the distance channel, and each SV head returns
three logits for SV genotypes 0, 1 and 2. Head biases were initialized to
the log genotype frequencies in the training samples, the loss was
categorical cross-entropy, the batches contained 32 samples, and the
dosage was $P(1)+2P(2)$. Training
followed Section~\ref{sec:cnn} with the median best epoch of this variant
(18 and 19 epochs on chr1 and chr2).

\begin{figure}[H]
\centering
\includegraphics[width=0.95\linewidth]{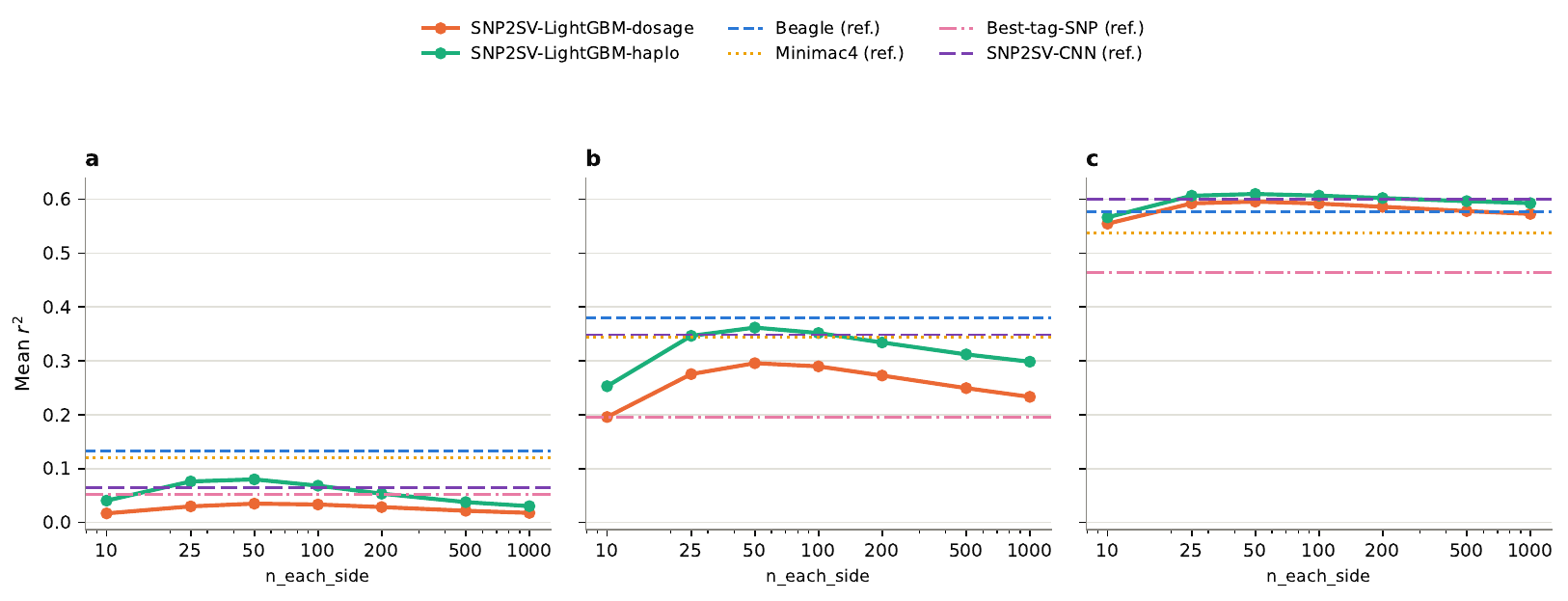}
\caption{Mean Pearson $r^2$ of per-SV LightGBM by \texttt{n\_each\_side}
for rare (a), low-frequency (b) and common (c) SVs, chr1 and chr2
combined. Beagle 5.4, Minimac4 4.1.6 and the
CNN use no flanking window, and the tag-SNP baseline is drawn at the
window we report for it ($\texttt{n\_each\_side}=1000$,
Section~\ref{sec:tagsnp}), so all four are horizontal reference lines. For both LightGBM strategies and
every MAF bin, $r^2$ peaks at $\texttt{n\_each\_side}=50$.}
\label{fig:ablation}
\end{figure}

\paragraph{2. Window size of per-SV LightGBM.}
For per-SV LightGBM, Pearson $r^2$ increased from
$\texttt{n\_each\_side}=10$ to a peak at 50 and then decreased steadily
up to 1000, for both strategies and in all three MAF bins
(Figure~\ref{fig:ablation}), indicating that windows narrower than 50
SNPs lose useful LD signal while wider windows add noise. Although the window was selected on the same
out-of-fold predictions on which it is reported, 50 was the optimum
independently in all four chromosome and strategy combinations and in all
three MAF bins.

\clearpage
\subsection*{Supplementary Tables}

\begin{table}[H]
\caption{Mean Pearson $r^2$ on common SVs (MAF~$\ge 5\%$) of the CNN,
Beagle 5.4 and Minimac4 4.1.6 on every autosome. SVs are matched across these three
methods only, so the counts and means on chr1 and chr2 differ slightly
from Table~\ref{tab:common-sv}, which matches seven methods. $\Delta$, mean
paired difference, CNN minus Beagle; CNN $>$ Beagle, percentage of SVs for
which the CNN was more accurate.\label{tab:genome-wide}}
\centering
\begin{tabular}{lrccccc}
\toprule
Chromosome & SVs & SNP2SV-CNN & Beagle & Minimac4 & $\Delta$ & CNN $>$ Beagle (\%) \\
\midrule
chr1 & 2{,}214 & 0.597 & 0.575 & 0.535 & $+0.022$ & 69 \\
chr2 & 2{,}545 & 0.602 & 0.578 & 0.538 & $+0.024$ & 71 \\
chr3 & 1{,}848 & 0.631 & 0.605 & 0.566 & $+0.026$ & 72 \\
chr4 & 2{,}129 & 0.624 & 0.602 & 0.563 & $+0.021$ & 70 \\
chr5 & 1{,}790 & 0.635 & 0.613 & 0.573 & $+0.022$ & 69 \\
chr6 & 1{,}957 & 0.657 & 0.630 & 0.595 & $+0.027$ & 72 \\
chr7 & 1{,}995 & 0.600 & 0.570 & 0.531 & $+0.030$ & 73 \\
chr8 & 1{,}529 & 0.632 & 0.615 & 0.575 & $+0.018$ & 68 \\
chr9 & 1{,}309 & 0.562 & 0.542 & 0.505 & $+0.020$ & 66 \\
chr10 & 1{,}710 & 0.570 & 0.541 & 0.505 & $+0.029$ & 73 \\
chr11 & 1{,}322 & 0.654 & 0.630 & 0.592 & $+0.025$ & 71 \\
chr12 & 1{,}484 & 0.648 & 0.627 & 0.584 & $+0.021$ & 68 \\
chr13 & 1{,}241 & 0.591 & 0.561 & 0.525 & $+0.030$ & 73 \\
chr14 & 920 & 0.606 & 0.583 & 0.539 & $+0.023$ & 71 \\
chr15 & 858 & 0.563 & 0.540 & 0.499 & $+0.023$ & 70 \\
chr16 & 1{,}081 & 0.561 & 0.538 & 0.498 & $+0.023$ & 71 \\
chr17 & 1{,}256 & 0.531 & 0.503 & 0.465 & $+0.028$ & 72 \\
chr18 & 916 & 0.592 & 0.573 & 0.532 & $+0.019$ & 66 \\
chr19 & 1{,}173 & 0.570 & 0.545 & 0.503 & $+0.025$ & 70 \\
chr20 & 1{,}021 & 0.476 & 0.439 & 0.411 & $+0.037$ & 71 \\
chr21 & 696 & 0.450 & 0.422 & 0.388 & $+0.028$ & 70 \\
chr22 & 760 & 0.484 & 0.464 & 0.426 & $+0.020$ & 68 \\
\midrule
All & 31{,}754 & 0.595 & 0.571 & 0.532 & $+0.025$ & 70 \\
\bottomrule
\end{tabular}
\end{table}

\begin{table}[H]
\caption{Mean Pearson $r^2$ for the CNN variants, per-SV LightGBM
($\texttt{n\_each\_side}=50$) and Beagle 5.4, on the matched common SV set of
Table~\ref{tab:common-sv} (chr1 $n=2{,}182$, chr2
$n=2{,}503$).\label{tab:cnn-variants}}
\centering
\begin{tabular}{llcc}
\toprule
Input & Method & chr1 & chr2 \\
\midrule
Phased   & SNP2SV-CNN, U-Net (main)       & 0.600 & 0.603 \\
         & SNP2SV-CNN, encoder only       & 0.593 & 0.596 \\
         & SNP2SV-LightGBM-haplo          & \textbf{0.609} & \textbf{0.613} \\
         & Beagle                  & 0.577 & 0.579 \\
\midrule
Unphased & SNP2SV-CNN, phase-free U-Net   & 0.571 & 0.572 \\
         & SNP2SV-LightGBM-dosage         & \textbf{0.597} & \textbf{0.599} \\
\bottomrule
\end{tabular}
\end{table}

\begin{table}[H]
\caption{Compute of each method on chr1 and chr2, read from the records of
the runs behind this paper. Beagle 5.4, Minimac4 4.1.6, LightGBM and the tag-SNP
baseline ran 111 folds and the CNN 10. Wall time per fold is the median
over folds. For the CNN it covers the training (1.8 minutes) and the
prediction of the held-out fold, and for LightGBM and the tag-SNP baseline
it covers the training of every SV model and its prediction, which run as
one step. Tuned LightGBM searches 20 configurations for each common SV.
Beagle and Minimac4 read the panel of 880 samples in every fold, so their
times reflect this design rather than the imputation of one cohort, and we
do not compare costs between methods. Peak memory is the peak resident
memory of one fold on the host; the GPU memory of the CNN was not recorded.
The CNN ran on one NVIDIA A100 GPU.\label{tab:compute}}
\centering
\small
\begin{tabular}{lcccc}
\toprule
 & & Per fold & Total & Peak memory \\
Method & Cores & (min) & (h) & (GB) \\
 & & chr1, chr2 & chr1, chr2 & chr1, chr2 \\
\midrule
Best-tag-SNP                 & 1 & 5.2, 5.3 & 9.6, 9.9 & 0.84, 0.85 \\
Minimac4                     & 4 & 0.5, 0.6 & 1.0, 1.0 & 0.09, 0.09 \\
Beagle                       & 4 & 0.2, 0.2 & 0.4, 0.4 & 6.2, 5.5 \\
SNP2SV-LightGBM-dosage       & 4 & 9.5, 10.2 & 17.7, 18.9 & 0.96, 0.97 \\
SNP2SV-LightGBM-haplo        & 4 & 12.7, 13.6 & 23.6, 25.4 & 1.7, 1.7 \\
SNP2SV-LightGBM-haplo, tuned & 4 & 63.9, 74.9 & 118.2, 136.8 & 1.7, 1.7 \\
SNP2SV-CNN                   & 4 + GPU & 2.0, 2.1 & 0.34, 0.35 & 1.7, 1.7 \\
\bottomrule
\end{tabular}
\end{table}

\clearpage
\subsection*{Supplementary Figures}

\begin{figure}[H]
\centering
\includegraphics[width=0.75\linewidth]{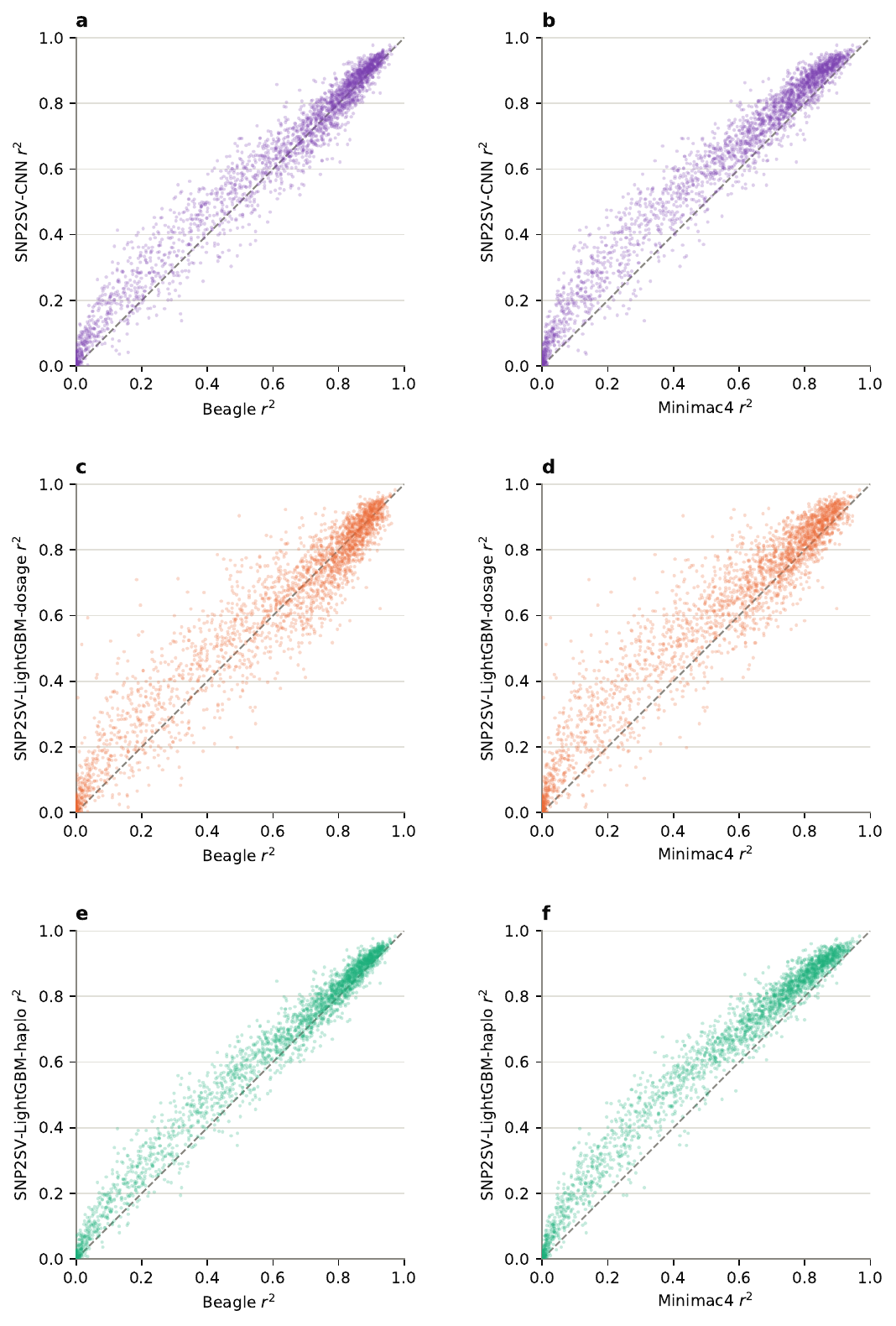}
\caption{Per-SV Pearson $r^2$ of SNP2SV-CNN (a, b), SNP2SV-LightGBM dosage
regression (c, d) and SNP2SV-LightGBM haplotype classification (e, f) against
Beagle 5.4 and Minimac4 4.1.6 for the common SVs of chr2, on the matched set of
Table~\ref{tab:common-sv} ($n=2{,}503$). LightGBM at
$\texttt{n\_each\_side}=50$. The dashed line marks equal accuracy. The
SNP2SV model was more accurate than the baseline for $71$ and $91\%$ of SVs
(a, b), $60$ and $79\%$ (c, d) and $82$ and $95\%$ (e, f).}
\label{fig:common-chr2}
\end{figure}

\begin{figure}[H]
\centering
\includegraphics[width=0.85\linewidth]{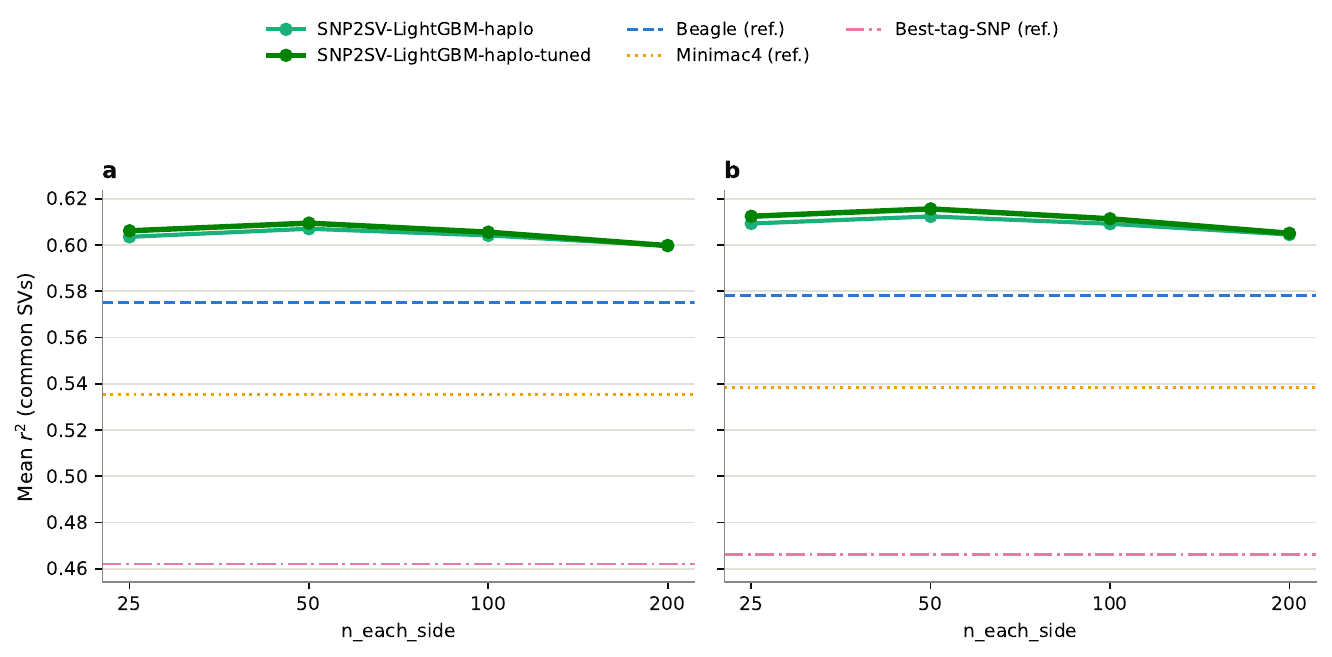}
\caption{Mean Pearson $r^2$ on common SVs by \texttt{n\_each\_side} for
tuned and untuned LightGBM haplotype classification on chr1 (a) and chr2 (b), with
Beagle 5.4 and Minimac4 4.1.6, which use no flanking window, and the tag-SNP
baseline at $\texttt{n\_each\_side}=1000$, as horizontal reference lines.
Tuning raises the mean $r^2$ by 0.001 to 0.003 at windows of 25 to 100
and changes it by less than 0.001 at a window of 200.}
\label{fig:tuned}
\end{figure}

\end{document}